\documentclass[10pt,twocolumn,letterpaper]{article}

\usepackage[pagenumbers]{wacv} 
\usepackage{fontawesome5}
\definecolor{wacvblue}{rgb}{0.21,0.49,0.74}
\usepackage[pagebackref,breaklinks,colorlinks,allcolors=wacvblue]{hyperref}
\usepackage{algorithm}
\usepackage{algpseudocode}

\newcommand{\copyrightnotice}[1]{%
    \AddToHookNext{shipout/foreground}{%
        \put(0.8125in,-10.0in){%
            \makebox(0,0)[lt]{%
                \parbox[t]{6.875in}{%
                    \normalfont
                    \fontsize{7}{8}\selectfont
                    \noindent
                    #1%
                }%
            }%
        }%
    }%
}

\def\wacvPaperID{3535} 
\def\confName{WACV}
\def\confYear{2027}

\title{BiWA: Bi-Level Weight Adaptation for Federated Domain Generalization under Partial Class Coverage}

\author{Aditya Kumar Singh\footnotemark[1], Rini Smita Thakur\footnotemark[1], Vinod K. Kurmi\\
Indian Institute of Science Education and Research Bhopal, India\\
{\tt\small \{adityas21, rinithakur, vinodkk\}@iiserb.ac.in}}

\begin{document}

\copyrightnotice{%
    \textcopyright{} 2027 IEEE.
    Personal use of this material is permitted.
    Permission from IEEE must be obtained for all other uses,
    in any current or future media, including
    reprinting/republishing this material for advertising
    or promotional purposes, creating new collective works,
    for resale or redistribution to servers or lists,
    or reuse of any copyrighted component of this work
    in other works.
}

\maketitle
\footnotetext[1]{Equal contribution.}
\begin{abstract}
Federated Domain Generalization (FedDG) aims to learn a privacy-preserving global model that generalizes well to unseen target domains. Existing FedDG methods commonly assume that each client corresponds to a distinct domain and contains samples from all classes, which is often unrealistic in practical federated scenarios. To overcome this limitation, we consider the more realistic setting: \textbf{Partial Class Coverage FedDG (PCC-FedDG)}, in which each source client observes only a subset of the global class space, while the unseen target domain is evaluated over the complete label space. We propose Bi-Level Weight Adaptation (BiWA), a unified training framework that jointly adapts learning contributions at the domain and class levels. BiWA is designed to address the coupled challenges of inter-domain imbalance and intra-domain class difficulty arising in the PCC-FedDG setting. At the domain level, BiWA dynamically adjusts server-side aggregation weights according to domain-wise generalization gaps, increasing the contribution of domains that are adversely affected by global aggregation. At the class level, BiWA adaptively re-weights the local training objective using validation-driven class difficulty scores, assigning greater importance to harder observed classes. By coordinating these two levels of adaptation, BiWA promotes more balanced transfer of domain- and class-specific knowledge and improves generalization to unseen target domains under PCC-FedDG.  Across PACS, OfficeHome, and TerraIncognita, BiWA consistently improves average target-domain performance over different baselines; on the PACS missing-class evaluation, it yields gains of $4.51$ percentage points in domain accuracy and $4.37$ points in C-Acc over FedAvg+GA.
\href{https://github.com/adityath1/BiWA}{\faGithub\ Code}
\end{abstract}
    
\section{Introduction}
\label{sec:intro}
FedDG aims to learn a global model from multiple decentralized source domains while preserving data privacy and achieving robust generalization to previously unseen target domains \cite{li2025fedgdsurvey,liu2021feddg}. Unlike conventional Domain Generalization (DG), where data from multiple source domains can typically be accessed jointly, federated learning (FL) restricts each client to its own local data. Consequently, many conventional DG approaches based on cross-domain feature comparison, domain-invariant representation learning, or meta-learning cannot be directly applied in federated environments \cite{lu2022domain,LIAO2023126273,8578664,NEURIPS2021_2a271795,10.5555/3504035.3504462}. Moreover, independent local optimization can bias client models toward their respective domain distributions, further complicating generalization to unseen domains.\\
\begin{figure}[t]
    \centering
    \includegraphics[width=\textwidth,height=0.30\textheight,keepaspectratio]{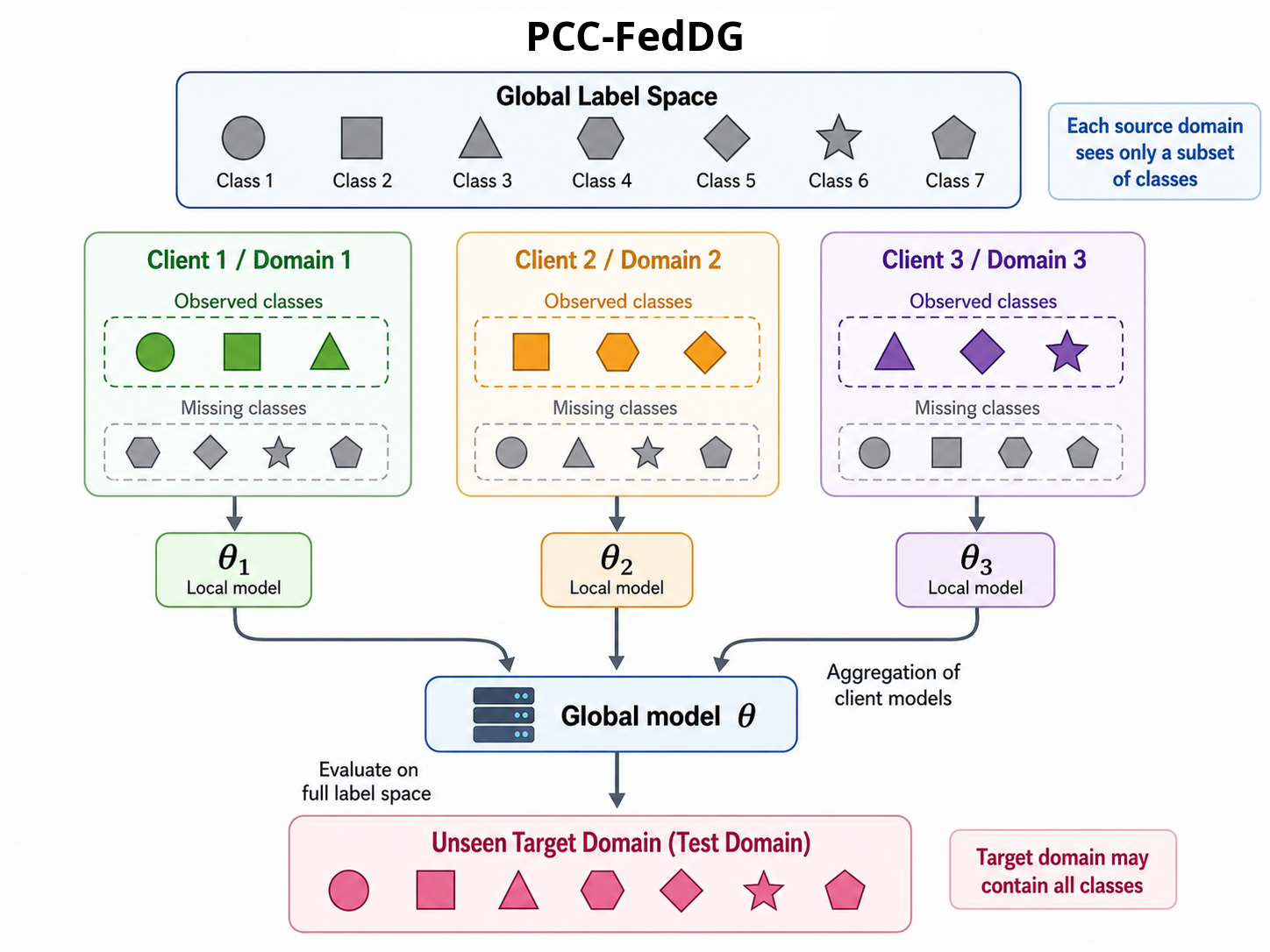}
    \caption{PCC-FedDG Setting. Each source domain observes only a subset of global classes, while the target domain is unseen during training and evaluated over the full label space.}
    \label{fig:class_subset_feddg}
\end{figure}
A largely implicit assumption in existing FedDG formulations is that, although source clients differ in their domain distributions, each client observes the complete global label space. In real-world settings, this assumption can be restrictive. Federated systems often exhibit \emph{label-space heterogeneity} in addition to domain heterogeneity. For example, in a federated healthcare system, each hospital may represent a different domain, but a small clinic may contain samples only for common diseases, while a specialized hospital may contain samples for rare diseases. Thus, each client observes only a subset of the global disease classes, resulting in missing classes and an incomplete local label space~\cite{zhang2023fedalign}. Similar label space heterogeneity appears in distributed wildlife monitoring, retail recognition, user-device learning. Thus, different clients can provide only \emph{partial coverage} of the global classification task. Related forms of non-identical client class sets, label-distribution skew, and vacant classes have been studied in federated learning \cite{zhang2023fedalign,li2021fedrs,zhang2022ldc,guo2025fedvls}, but their interaction with domain generalization to an unseen target domain remains comparatively underexplored.\\
Building on this observation, a more realistic \textbf{partial class coverage FedDG (PCC-FedDG)} setting is considered, where each client corresponds to a distinct source domain and has access to only a subset of the global classes. The class subsets are constructed such that the union across all clients covers the complete label space, even though individual clients may not observe all classes. During evaluation, the learned global model is tested on an unseen target domain over the full label space, requiring it to recognize classes that may be absent in specific source domains during training. Partial class coverage therefore provides a more general formulation in which domain heterogeneity and label-space heterogeneity occur simultaneously.\\
PCC-FedDG setting
has two key challenges: inter-domain imbalance, where some domains may dominate the aggregation
process, and intra-domain class difficulty, where certain classes within a client are harder to learn, underrepresented or entirely missing from that client’s local label space. These challenges motivate the
need for adaptive mechanisms that balance both domain-level and class-level learning difficulty under complex PCC-FedDG.\\
To address the above challenges, we propose \textbf{Bi-Level Weight Adaptation (BiWA)}, a unified framework that dynamically adapts learning contributions at two complementary levels. At the \emph{domain level}, BiWA adjusts server-side aggregation weights according to domain-wise generalization gaps, increasing the contribution of source domains that are more adversely affected by global aggregation. At the \emph{class level}, BiWA adapts the local training objective using validation-driven class difficulty estimates, assigning greater importance to harder observed classes. These two adaptations jointly regulate how domain-specific and class-specific information enters the global model.

Our main contributions are summarized as follows:

\begin{itemize}
\item \textbf{FedDG under partial class coverage.} We formulate a more general and practically motivated FedDG setting in which each source domain observes only a subset $\mathcal{C}_i$ of the global label space, while the union of source-domain class sets covers the complete task and the unseen target domain is evaluated over all classes. Standard FedDG is recovered as the special case of complete class coverage.

\item \textbf{Bi-Level Weight Adapatation(BiWA)} We propose \textbf{BiWA}, which jointly adapts server-side domain aggregation weights using domain-wise generalization difficulty and client-side class weights using validation-driven class difficulty. BiWA provides a unified mechanism for regulating learning contributions at both domain and class granularities under partial class coverage.

\item \textbf{Evaluation of cross-domain class transfer.} We conduct extensive experiments on PACS, OfficeHome, and TerraIncognita using multiple FL backbones and evaluate domain accuracy, class-averaged accuracy, and missing-class recognition. \textbf{Existing baselines are re-evaluated in the PCC-FedDG setting for fair comparison.} The results demonstrate consistent improvements and show that BiWA strengthens the transfer of class-specific knowledge across heterogeneous source domains.

\end{itemize}

\section{Related Work}
\subsection{Federated Learning (FL) under Heterogeneity}

FL is a distributed training paradigm where multiple clients collaboratively train a shared global model without sharing raw data. The canonical algorithm, FedAvg \cite{mcmahan2017fedavg}, alternates between local optimization and server-side aggregation, typically weighting client updates according to local dataset size. Although FedAvg is simple and communication efficient, it assumes that the client data distributions are reasonably similar. In practice, clients often hold highly heterogeneous and non independent and identically distributed (non IID) data. The presence of non-IID data introduces challenges such as increased communication overhead, skewed class distributions, and heterogeneous local model updates, all of which adversely impact the convergence and overall performance of FL ~\cite{10468591}.  A number of FL methods have been proposed to mitigate this issue from an optimization or normalization perspective. FedProx \cite{li2020fedprox} adds a proximal regularizer that keeps local updates close to the global model and stabilizes training under strong heterogeneity. FedBN \cite{li2021fedbn} keeps batch normalization layers client specific while sharing the remaining parameters, which helps when feature statistics differ significantly between domains.

More recent methods explicitly consider generalization and robustness aspects of FL. Yan and Guo~\cite{yan2024local} propose FedLGF, which promotes local and global flatness to improve generalization to unseen domains. Liao et al.\ propose FedDIM \cite{liao2025feddim}, which leverages decision insight matrices to promote invariant decision-making across heterogeneous client domains. However, the primary focus of most FL work remains either optimization stability or personalized performance across clients, rather than generalization to unseen domains.

Label-space heterogeneity introduces an additional challenge, as clients may observe highly imbalanced distributions or only subsets of the global classes. Existing methods address class imbalance through local reweighting or aggregation adjustment, but are generally not designed for generalization to unseen domains. Partial class access and vacant classes further complicate federated optimization because some clients provide no direct supervision for particular labels \cite{li2021fedrs,zhang2022ldc,guo2025fedvls}.

\subsection{Federated Domain Generalization (FedDG)}

Federated Domain Generalization (FedDG) aims to train a global model from multiple source clients that generalizes to unseen target domains while preserving the decentralized constraints of FL. Existing approaches improve cross-domain robustness through feature alignment, augmentation, regularization, and adaptive optimization. 
Chen et al.\ \cite{chen2023federated} employ cross-client style transfer to improve generalization across source domains, while Nguyen et al.\ propose FedSR \cite{nguyen2022fedsr}, which employs representation regularization to improve generalization to unseen domains.

Generalization Adjustment (GA) \cite{zhang2023ga} addresses domain-level imbalance by adapting server aggregation weights according to client-wise generalization gaps, thereby reducing the dominance of easy or majority domains. Complementary methods such as FedLGF \cite{yan2024local} and FedDIM \cite{liao2025feddim} improve generalization through local and global flatness regularization and domain-invariant decision learning, respectively. However, existing FedDG methods primarily address domain heterogeneity and generally assume that each source domain provides supervision over a common, effectively complete label space.

BiWA instead considers PCC-FedDG, where different source domains observe different subsets of the global classes. Unlike GA, which adapts only domain-level aggregation, BiWA jointly regulates learning at two levels: domain-level weights control each client's contribution during global aggregation, while class-level weights emphasize difficult observed classes during local optimization, inspired by difficulty-aware reweighting \cite{sinha2020classwise,sinha2022classdifficulty}. This bi-level formulation directly addresses the coupled domain and class heterogeneity induced by partial class coverage.

\section{Methodology}
\setlength{\textfloatsep}{6pt}
\subsection{Partial Class-Coverage Formulation}
We consider PCC-FedDG, where each client corresponds to one source domain and data remain local. Let $S = \{D_1, D_2, \ldots, D_M\}$ denote the set of $M$ source domains, and let $D_{\mathrm{test}}$ denote an unseen target domain used only for evaluation. The global label space is $\mathcal{C} = \{0, 1, \ldots, C-1\}$. In standard FedDG, every source domain contains samples from all classes in \(\mathcal{C}\). We instead study a harder \textbf{\emph{PCC FedDG}} setting. Each source domain \(D_i\) is associated with a domain-specific class subset
$
\mathcal{C}_i \subseteq \mathcal{C},
$ and the retained training and validation samples in $D_i$ have labels only in  $\mathcal{C}_i$. To explicitly represent the partial class-coverage structure, we
define the class-coverage indicator
$A_{ic}=\mathbf{1}\{c\in\mathcal{C}_i\},$
where $A_{ic}=1$ indicates that class $c$ is observed in source
domain $i$, and $A_{ic}=0$ otherwise.

The subsets satisfy
$
\bigcup_{i=1}^{M}\mathcal{C}_i=\mathcal{C},
$
so every global class appears in at least one source domain, but not necessarily in all domains. The unseen target domain \(D_{\text{test}}\) always retains the full label space \(\mathcal{C}\). 
 Each source domain is split into local training and validation sets: $ \mathcal{D}_i^{\mathrm{tr}}$ and 
 $\mathcal{D}_i^{\mathrm{val}}.$
Let \(\theta^{(t)}\) denote the global model at communication round \(t\), and let \(\theta_i^{(t)}\) denote the locally updated model returned by client \(i\).
\subsection{Partial Class-Coverage Protocol construction}

Given the number of classes per source domain \(K\), we construct source-domain subsets \(\{\mathcal{C}_i\}_{i=1}^{M}\) such that \(|\mathcal{C}_i|=K\) for all \(i\), every class in \(\mathcal{C}\) is assigned to at least one source domain, and any remaining slots are filled by sampling additional classes. For each source domain \(D_i\), all training and validation samples whose labels are outside \(\mathcal{C}_i\) are removed. No target-domain samples are used for training, validation, model selection, or class-subset construction.
\begin{figure}[t]
    \centering
    \includegraphics[width=\textwidth,height=0.60\textheight,keepaspectratio]{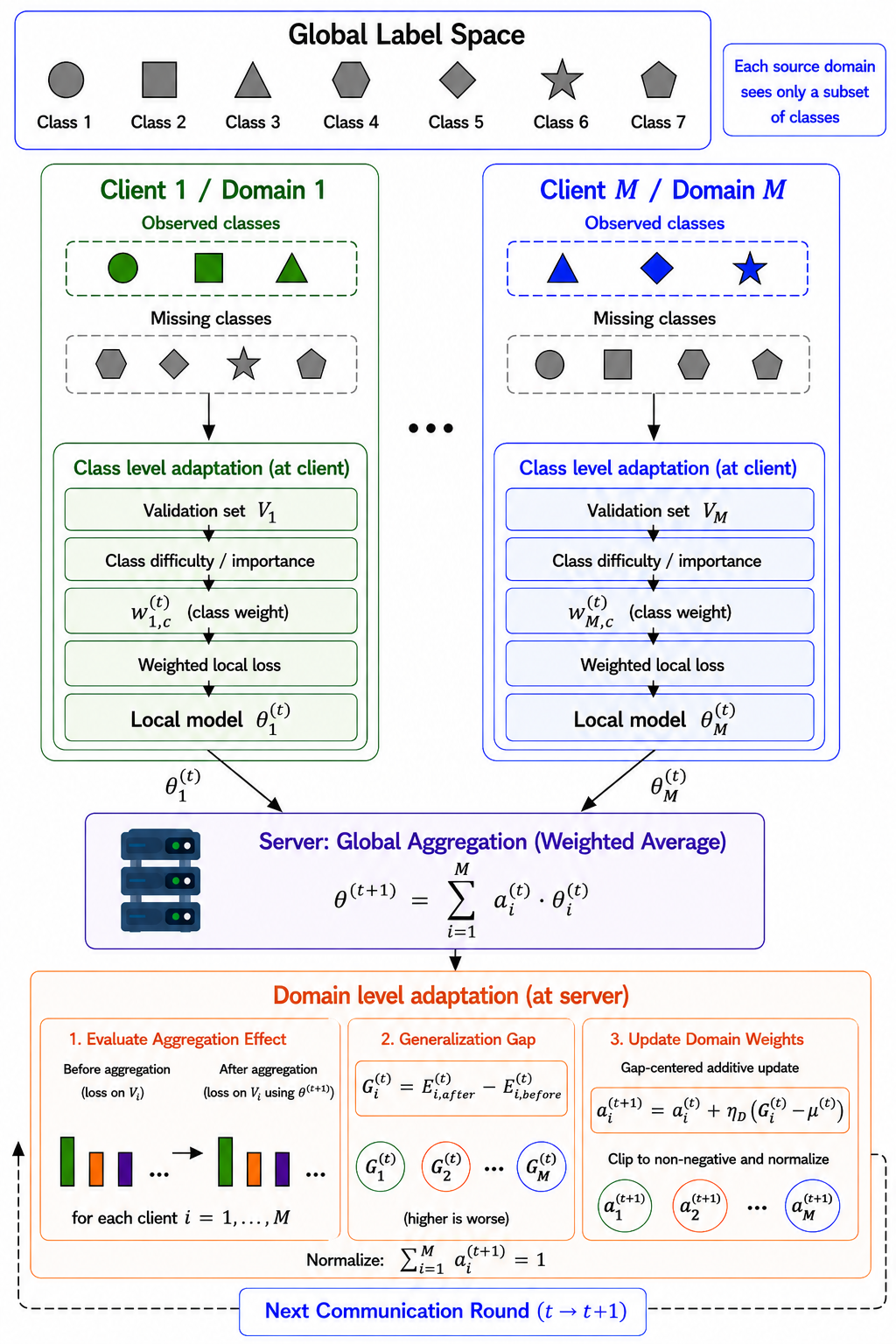}
    \caption{Overview of the proposed Bi-Level Weight Adaptation (BiWA) framework for PCC-FedDG. Each source client observes only a subset of the global label space and performs class-level adaptation by assigning larger weights to difficult observed classes during local training. The resulting local models are aggregated at the server using adaptive domain-level weights. After aggregation, domain-wise generalization gaps are evaluated to update the domain weights for the next communication round.}
    \label{fig:biwa_framework}
\end{figure}

\subsection{Bi-Level Weight Adaptation (BiWA)}
\label{sec:biwa}

Under PCC-FedDG, source domains differ both in their data
distributions and in the class-specific supervision available locally.
Moreover, the observed classes may exhibit different learning
difficulties. Consequently, learning contributions need to be regulated
at two complementary levels.

We introduce \textbf{BiWA}, which adapts
learning contributions at the class and domain levels. Let
$w_{i,c}^{(t)}$ denote the class-level weight assigned to an observed
class $c\in\mathcal{C}_i$ of source domain $\mathcal{D}_i$ at
communication round $t$, and let $a_i^{(t)}$ denote the domain-level
aggregation weight assigned to source domain $\mathcal{D}_i$. The
class-level weights $w_{i,c}^{(t)}$ regulate local optimization within each client,
whereas the domain-level weights regulate the contribution of the
resulting client models during global aggregation.


\subsubsection{Class-Level Weight Adaptation (CLA)}

At the beginning of communication round $t$, source client $i$
receives the current global model $\theta^{(t)}$. The received model is
evaluated on the client's local validation set
$\mathcal{D}_i^{\mathrm{val}}$ to estimate the learning difficulty of
the classes observed in that domain. For each observed class $c\in\mathcal{C}_i$, the class-wise validation
accuracy is defined as

$$
\operatorname{acc}_{i,c}^{(t)}
=
\frac{
N_{i,c}^{\mathrm{correct},(t)}
}{
N_{i,c}^{(t)}
},
$$

where $N_{i,c}^{(t)}$ denotes the number of validation samples belonging
to class $c$ in source domain $i$, and
$N_{i,c}^{\mathrm{correct},(t)}$ denotes the number of those samples
correctly classified by $\theta^{(t)}$.

The class-wise validation accuracy is converted into a difficulty score:

$$
d_{i,c}^{(t)}
=
\left(
1-\operatorname{acc}_{i,c}^{(t)}
\right)^{\gamma}
+
\epsilon,
$$

where $\gamma>0$ controls the sensitivity of the weighting mechanism to
class difficulty and $\epsilon>0$ prevents the difficulty score from
becoming exactly zero.

The corresponding class-level weight is obtained by normalizing the
difficulty score by the mean difficulty across all observed classes of
source domain $i$:

$$
w_{i,c}^{(t)}
=
\frac{
d_{i,c}^{(t)}
}{
\frac{1}{|\mathcal{C}_i|}
\sum_{c'\in\mathcal{C}_i}
d_{i,c'}^{(t)}
}.
$$

This normalization satisfies

$$
\frac{1}{|\mathcal{C}_i|}
\sum_{c\in\mathcal{C}_i}
w_{i,c}^{(t)}
=
1.
$$

Thus, class-level adaptation changes the relative emphasis among the
observed classes without systematically changing the average
class-weight scale of the local objective. Classes with above-average
difficulty receive weights greater than one, whereas classes with
below-average difficulty receive weights smaller than one. Using the class-coverage indicator $A_{ic}$ defined in
Section~3.1, class-specific supervision is available from source
domain $i$ only when $A_{ic}=1$.  The resulting class weights
$w_{i,c}^{(t)}$ are kept fixed throughout the local optimization of
communication round $t$.

\subsubsection{Class-Weighted Local Optimization}

Let $\mathcal{B}_i$ denote a mini-batch sampled from the local training
set of source client $i$. For each class $c\in\mathcal{C}$, define the
subset of mini-batch samples belonging to class $c$ as

$$
\mathcal{B}_{i,c}
=
\left\{
(x,y)\in\mathcal{B}_i
:
y=c
\right\}.
$$

For a sample $(x,c)\in\mathcal{B}_{i,c}$, the standard cross-entropy
loss under model parameters $\theta$ is

$$
\ell^{\mathrm{CE}}(x,c;\theta)
=
-\log p_{\theta}(c\mid x).
$$

We define the class-specific contribution to the mini-batch loss as

$$
\mathcal{L}_{i,c}
\left(
\mathcal{B}_i;\theta
\right)
=
\frac{1}{|\mathcal{B}_i|}
\sum_{(x,c)\in\mathcal{B}_{i,c}}
\ell^{\mathrm{CE}}(x,c;\theta).
$$

The class-weighted local objective at communication round $t$ is then

$$
\mathcal{L}_i^{(t)}
\left(
\mathcal{B}_i;\theta
\right)
=
\sum_{c\in\mathcal{C}}
A_{ic}
w_{i,c}^{(t)}
\mathcal{L}_{i,c}
\left(
\mathcal{B}_i;\theta
\right).
$$

Here, $A_{ic}$ explicitly represents the partial class-coverage
structure. If $A_{ic}=0$, class $c$ is absent from source domain $i$
and therefore contributes no direct class-specific supervision during
local optimization. If $A_{ic}=1$, its contribution is scaled by the
adaptive class-level weight $w_{i,c}^{(t)}$. In practice, an absent
class does not appear in $\mathcal{B}_i$; $A_{ic}$ is retained in the
formulation to make the partial class-coverage structure explicit.

Client $i$ initializes its local model from the received global model: $\theta_i^{(t,0)}=
\theta^{(t)}.
$

The client then performs local stochastic gradient descent for $E$
epochs using the class-weighted objective. Let $s$ index individual SGD
steps across the local epochs. For mini-batch
$\mathcal{B}_i^{(s)}$, the update is

$$
\theta_i^{(t,s+1)}
=
\theta_i^{(t,s)}
-
\alpha
\nabla_{\theta}
\mathcal{L}_i^{(t)}
\left(
\mathcal{B}_i^{(s)};
\theta_i^{(t,s)}
\right),
$$

where $\alpha$ denotes the local learning rate. After completing all
local SGD steps, the resulting client model is denoted by $
\theta_i^{(t)}.
$

Each source client then transmits $\theta_i^{(t)}$ to the server, while
its training data, validation data, class-wise validation statistics,
and class-level weights remain local.

\begin{algorithm}[t]
\caption{Bi-Level Weight Adaptation (BiWA)}
\label{alg:biwa}
\begin{algorithmic}[1]

\Require Initial model $\theta^{(0)}$, source domains
$\{\mathcal{D}_i\}_{i=1}^{M}$, class sets $\{\mathcal{C}_i\}_{i=1}^{M}$,
rounds $T$, local epochs $E$, learning rate $\alpha$,
difficulty exponent $\gamma$, numerical stabilizer $\epsilon>0$,
domain adaptation rate $\eta_D$

\State Initialize $a_i^{(0)} \gets 1/M,\ \forall i$

\For{$t=0,\ldots,T-1$}

    \Statex \textbf{Class-Level Adaptation (at client)}

    \ForAll{$i=1,\ldots,M$ \textbf{ in parallel}}
        \ForAll{$c\in\mathcal{C}_i$}
            \State $\operatorname{acc}_{i,c}^{(t)}
            \gets \operatorname{Acc}
            (\theta^{(t)},\mathcal{D}_{i,c}^{\mathrm{val}})$
            \State $d_{i,c}^{(t)}
            \gets (1-\operatorname{acc}_{i,c}^{(t)})^\gamma+\epsilon$
        \EndFor

        \State $\displaystyle
        w_{i,c}^{(t)}
        \gets
        \frac{d_{i,c}^{(t)}}
        {\frac{1}{|\mathcal{C}_i|}
        \sum_{c'\in\mathcal{C}_i}d_{i,c'}^{(t)}},
        \quad c\in\mathcal{C}_i$

        \State $\displaystyle
        \theta_i^{(t)}
        \gets
        \operatorname{LocalSGD}
        (\theta^{(t)},\mathcal{D}_i^{\mathrm{tr}},
        w_i^{(t)},E,\alpha)$

        \State $\displaystyle
        E_{i,\mathrm{before}}^{(t)}
        \gets
        \mathcal{L}_{\mathrm{val}}
        (\theta_i^{(t)};\mathcal{D}_i^{\mathrm{val}})
        $
        
    \algrenewtext{EndFor}{\algorithmicend\ \algorithmicfor}    
    \EndFor

    \Statex \textbf{Global Aggregation}

    \State $\displaystyle
    \theta^{(t+1)}
    \gets
    \sum_{i=1}^{M}a_i^{(t)}\theta_i^{(t)}$

    \Statex \textbf{Domain-Level Adaptation (at server)}

    \ForAll{$i=1,\ldots,M$}
        \State $\displaystyle
        E_{i,\mathrm{after}}^{(t)}
        \gets
        \mathcal{L}_{\mathrm{val}}
        (\theta^{(t+1)};\mathcal{D}_i^{\mathrm{val}})$
        \State $\displaystyle
        G_i^{(t)}
        \gets
        E_{i,\mathrm{after}}^{(t)}
        -
        E_{i,\mathrm{before}}^{(t)}$
    \EndFor

    \State $\displaystyle
    \mu^{(t)}
    \gets
    \frac{1}{M}\sum_{i=1}^{M}G_i^{(t)}$

    \State $\displaystyle
    \widetilde a_i^{(t+1)}
    \gets
    a_i^{(t)}+\eta_D(G_i^{(t)}-\mu^{(t)}),
    \quad \forall i$

    \State $\displaystyle
    a_i^{(t+1)}
    \gets
    \frac{[\widetilde a_i^{(t+1)}]_+}
    {\sum_{j=1}^{M}[\widetilde a_j^{(t+1)}]_+},
    \quad \forall i$

\EndFor

\State \Return $\theta^{(T)}$

\end{algorithmic}
\end{algorithm}
\subsubsection{Domain-Level Weight Adaptation (DLA)}

After receiving the locally trained models
$\{\theta_i^{(t)}\}_{i=1}^{M}$, the server performs domain-level
aggregation using the current domain weights
$\{a_i^{(t)}\}_{i=1}^{M}$.

Following generalization-gap-based adaptive aggregation
\cite{zhang2023ga}, the locally trained model
$\theta_i^{(t)}$ is evaluated on the local validation set
$\mathcal{D}_i^{\mathrm{val}}$, yielding the pre-aggregation validation
loss $
E_i^{\mathrm{before},(t)}.$ Using the current domain-level weights, the server constructs the next
global model as
$\theta^{(t+1)}
=
\sum_{i=1}^{M}
a_i^{(t)}
\theta_i^{(t)}.
$ The newly aggregated model $\theta^{(t+1)}$ is subsequently evaluated
on the same validation set $\mathcal{D}_i^{\mathrm{val}}$, yielding the
post-aggregation validation loss
$
E_i^{\mathrm{after},(t)}.
$ 

The domain-wise generalization gap is defined as

$$
G_i^{(t)}
=
E_i^{\mathrm{after},(t)}
-
E_i^{\mathrm{before},(t)}.
$$

A larger positive value of $G_i^{(t)}$ indicates that global
aggregation causes greater degradation on source domain $i$. The mean
generalization gap across all source domains is

$$
\mu^{(t)}
=
\frac{1}{M}
\sum_{i=1}^{M}
G_i^{(t)}.
$$

The domain-level weights are updated according to their deviations from
the mean gap:

$$
\widetilde{a}_i^{(t+1)}
=
a_i^{(t)}
+
\eta_{\mathrm{D}}
\left(
G_i^{(t)}
-
\mu^{(t)}
\right),
$$

where $\eta_{\mathrm{D}}>0$ denotes the domain-level adaptation rate.
Thus, domains experiencing larger-than-average aggregation-induced
degradation receive greater influence in the subsequent communication
round, whereas relatively well-served domains receive lower influence. Both validation losses are computed locally by client i, which communicates only the resulting scalar generalization gap $G_i^{(t)}$ to the server.

The updated coefficients are clipped to ensure non-negativity and
renormalized as

$$
a_i^{(t+1)}
=
\frac{
[\widetilde{a}_i^{(t+1)}]_+
}{
\sum_{j=1}^{M}
[\widetilde{a}_j^{(t+1)}]_+
},
\qquad
[x]_+ := \max(x,0).
$$

Consequently, $
a_i^{(t+1)}\geq 0,
\qquad
\sum_{i=1}^{M}
a_i^{(t+1)}
=
1.
$ The updated coefficients $a_i^{(t+1)}$ are used during global
aggregation in the next communication round.

\subsubsection{Bi-Level Interaction}

The two components of BiWA regulate different stages of the same
federated optimization process. The class-level weight
$w_{i,c}^{(t)}$ determines the relative contribution of class $c$
during local optimization, whereas the domain-level weight
$a_i^{(t)}$ determines how strongly the resulting client model
contributes during global aggregation.

To make this interaction explicit, consider, for analytical
interpretation only, a single local gradient step initialized from
$\theta^{(t)}$. The resulting update for client $i$ is

$$
\theta_i^{(t,1)}
=
\theta^{(t)}
-
\alpha
\sum_{c\in\mathcal{C}}
A_{ic}
w_{i,c}^{(t)}
\nabla_{\theta}
\mathcal{L}_{i,c}
\left(
\mathcal{B}_i;
\theta^{(t)}
\right).
$$

Define the corresponding single-step local update as

$$
\widehat{\Delta}_i^{(t)}
=
\theta_i^{(t,1)}
-
\theta^{(t)}.
$$

Then,

$$
\widehat{\Delta}_i^{(t)}
=
-\alpha
\sum_{c\in\mathcal{C}}
A_{ic}
w_{i,c}^{(t)}
\nabla_{\theta}
\mathcal{L}_{i,c}
\left(
\mathcal{B}_i;
\theta^{(t)}
\right).
$$

Under this single-step interpretation, the corresponding weighted
global update is

$$
\widehat{\Delta}^{(t)}
=
\sum_{i=1}^{M}
a_i^{(t)}
\widehat{\Delta}_i^{(t)}.
$$

Substituting the class-weighted local update gives
$
\widehat{\Delta}^{(t)}
=
-\alpha
\sum_{i=1}^{M}
\sum_{c\in\mathcal{C}}
A_{ic}
a_i^{(t)}
w_{i,c}^{(t)}
\nabla_{\theta}
\mathcal{L}_{i,c}
\left(
\mathcal{B}_i;
\theta^{(t)}
\right).
$

This expression exposes the interaction between class-level and
domain-level adaptation. Under this analytical interpretation, the
effective bi-level weighting coefficient associated with source domain
$i$ and class $c$ is

$$
\Omega_{i,c}^{(t)}
=
A_{ic}
a_i^{(t)}
w_{i,c}^{(t)}.
$$

The coefficient $\Omega_{i,c}^{(t)}$ is not an additional learned or
optimized parameter. Rather, it summarizes the combined weighting
applied to an available domain-class pair. Specifically, $A_{ic}$
determines whether direct supervision for class $c$ exists in source
domain $i$, $w_{i,c}^{(t)}$ controls its relative emphasis during local
optimization, and $a_i^{(t)}$ controls the contribution of the
corresponding source during global aggregation.

\begin{table*}[t]
\centering
\scriptsize
\setlength{\tabcolsep}{3.5pt}
\renewcommand{\arraystretch}{0.95}

\begin{tabular}{lccccc}
\toprule
\textbf{Method} &
\textbf{P} &
\textbf{A} &
\textbf{C} &
\textbf{S} &
\textbf{Avg.} \\
\midrule

AM + GA \cite{xu2021fourier,zhang2023ga}
& $82.13 \pm 1.12$
& $58.15 \pm 1.36$
& $\mathbf{61.71 \pm 1.18}$
& $61.31 \pm 1.09$
& $65.82 \pm 0.93$ \\

AM + BiWA (Ours)
& $\mathbf{84.23 \pm 0.94}$
& $\mathbf{62.01 \pm 1.08}$
& $59.14 \pm 1.01$
& $\mathbf{62.29 \pm 0.88}$
& $\mathbf{66.92 \pm 0.79}$ \\

\addlinespace[1pt]

SCAFFOLD + GA \cite{karimireddy2020scaffold,zhang2023ga}
& $80.78 \pm 1.21$
& $50.20 \pm 1.58$
& $51.11 \pm 1.44$
& $62.56 \pm 1.19$
& $61.16 \pm 1.08$ \\

SCAFFOLD + BiWA (Ours)
& $\mathbf{82.34 \pm 0.96}$
& $\mathbf{50.76 \pm 1.17}$
& $\mathbf{57.12 \pm 1.03}$
& $\mathbf{63.04 \pm 0.94}$
& $\mathbf{63.32 \pm 0.83}$ \\

\addlinespace[1pt]

FedProx + GA \cite{li2020fedprox,zhang2023ga}
& $82.51 \pm 1.18$
& $51.86 \pm 1.64$
& $57.08 \pm 1.42$
& $\mathbf{57.42 \pm 1.37}$
& $62.22 \pm 1.06$ \\

FedProx + BiWA (Ours)
& $\mathbf{84.51 \pm 0.92}$
& $\mathbf{52.59 \pm 1.21}$
& $\mathbf{60.11 \pm 1.08}$
& $56.32 \pm 1.15$
& $\mathbf{63.35 \pm 0.84}$ \\

\addlinespace[1pt]

FedAvg + GA \cite{mcmahan2017fedavg,zhang2023ga}
& $77.31 \pm 1.15$
& $48.19 \pm 1.68$
& $56.10 \pm 1.37$
& $64.01 \pm 1.49$
& $61.40 \pm 1.12$ \\

FedAvg + BiWA (Ours)
& $\mathbf{79.91 \pm 0.88}$
& $\mathbf{50.23 \pm 1.02}$
& $\mathbf{58.61 \pm 0.93}$
& $\mathbf{66.73 \pm 0.97}$
& $\mathbf{63.87 \pm 0.81}$ \\

\bottomrule
\end{tabular}

\caption{PACS domain accuracy (\%) under PCC-FedDG. Mean $\pm$
standard deviation over three runs; the better result within each
baseline--BiWA pair is bold.}
\label{tab:pacs-subset-acc}
\end{table*}

\begin{table*}[t]
\centering
\scriptsize
\setlength{\tabcolsep}{3.5pt}
\renewcommand{\arraystretch}{0.95}

\begin{tabular}{lccccc}
\toprule
\textbf{Method} &
\textbf{P} &
\textbf{A} &
\textbf{C} &
\textbf{R} &
\textbf{Avg.} \\
\midrule

AM + GA \cite{xu2021fourier,zhang2023ga}
& $60.96 \pm 1.21$
& $44.75 \pm 1.38$
& $44.81 \pm 1.31$
& $58.71 \pm 1.12$
& $52.31 \pm 0.97$ \\

AM + BiWA (Ours)
& $\mathbf{61.84 \pm 0.98}$
& $\mathbf{45.62 \pm 1.09}$
& $\mathbf{45.53 \pm 1.04}$
& $\mathbf{59.48 \pm 0.91}$
& $\mathbf{53.12 \pm 0.97}$ \\

\addlinespace[1pt]

SCAFFOLD + GA \cite{karimireddy2020scaffold,zhang2023ga}
& $61.28 \pm 1.18$
& $\mathbf{46.72 \pm 1.42}$
& $41.31 \pm 1.37$
& $61.05 \pm 1.09$
& $52.59 \pm 0.96$ \\

SCAFFOLD + BiWA (Ours)
& $\mathbf{61.95 \pm 0.94}$
& $46.38 \pm 1.07$
& $\mathbf{42.18 \pm 1.02}$
& $\mathbf{63.04 \pm 0.88}$
& $\mathbf{53.39 \pm 0.79}$ \\

\addlinespace[1pt]

FedProx + GA \cite{li2020fedprox,zhang2023ga}
& $57.36 \pm 1.29$
& $45.78 \pm 1.63$
& $40.32 \pm 1.54$
& $60.32 \pm 1.18$
& $50.95 \pm 1.09$ \\

FedProx + BiWA (Ours)
& $\mathbf{60.44 \pm 1.02}$
& $\mathbf{47.01 \pm 1.28}$
& $\mathbf{40.64 \pm 1.17}$
& $\mathbf{60.87 \pm 0.96}$
& $\mathbf{52.24 \pm 0.88}$ \\

\addlinespace[1pt]

FedAvg + GA \cite{mcmahan2017fedavg,zhang2023ga}
& $61.00 \pm 1.35$
& $45.57 \pm 1.81$
& $42.47 \pm 1.64$
& $61.44 \pm 1.19$
& $52.62 \pm 1.07$ \\

FedAvg + BiWA (Ours)
& $\mathbf{62.30 \pm 0.96}$
& $\mathbf{47.10 \pm 1.18}$
& $\mathbf{43.70 \pm 1.09}$
& $\mathbf{62.80 \pm 0.93}$
& $\mathbf{53.98 \pm 0.88}$ \\

\bottomrule
\end{tabular}

\caption{OfficeHome domain accuracy (\%) under PCC-FedDG. Mean $\pm$
standard deviation over three runs; the better result within each
baseline--BiWA pair is bold.}
\label{tab:officehome-subset-acc}

\end{table*}

\begin{table*}[!]
\centering
\small
\setlength{\tabcolsep}{5pt}
\renewcommand{\arraystretch}{1.10}

\begin{tabular}{lccccc}
\toprule
\textbf{Method} &
\textbf{L38} &
\textbf{L100} &
\textbf{L43} &
\textbf{L46} &
\textbf{Avg.} \\
\midrule

FedAvg + GA \cite{mcmahan2017fedavg,zhang2023ga}
& $33.15 \pm 0.92$
& $29.56 \pm 0.85$
& $26.81 \pm 0.78$
& $24.17 \pm 0.74$
& $28.42 \pm 0.82$ \\

FedAvg + BiWA (Ours)
& $\mathbf{35.42 \pm 0.88}$
& $\mathbf{30.18 \pm 0.81}$
& $\mathbf{28.76 \pm 0.76}$
& $\mathbf{25.06 \pm 0.70}$
& $\mathbf{29.86 \pm 0.79}$ \\

\bottomrule
\end{tabular}
\caption{TerraIncognita domain accuracy (\%) under PCC-FedDG. Results are averaged over three independent runs and
reported as mean $\pm$ standard deviation. The better result is shown
in bold.}
\label{tab:terraincognita-subset-acc}

\end{table*}

\begin{table*}[!]
\centering
\scriptsize
\setlength{\tabcolsep}{2.8pt}
\renewcommand{\arraystretch}{0.95}

\resizebox{0.92\textwidth}{!}{%
\begin{tabular}{lccccc ccccc}
\toprule
& \multicolumn{5}{c}{\textbf{PACS}}
& \multicolumn{5}{c}{\textbf{OfficeHome}} \\
\cmidrule(lr){2-6}
\cmidrule(lr){7-11}

\textbf{Method}
& \textbf{P} & \textbf{A} & \textbf{C} & \textbf{S} & \textbf{Avg.}
& \textbf{P} & \textbf{A} & \textbf{C} & \textbf{R} & \textbf{Avg.} \\
\midrule

AM + GA \cite{xu2021fourier,zhang2023ga}
& $82.34$ & $62.37$ & $\mathbf{67.10}$ & $68.27$ & $70.02$
& $60.26$ & $42.35$ & $44.94$ & $57.00$ & $51.14$ \\

AM + BiWA (Ours)
& $\mathbf{84.42}$ & $\mathbf{65.64}$ & $65.45$
& $\mathbf{68.60}$ & $\mathbf{71.03}$
& $\mathbf{61.32}$ & $\mathbf{43.38}$ & $\mathbf{45.71}$
& $\mathbf{58.09}$ & $\mathbf{52.15}$ \\

\addlinespace[1pt]

SCAFFOLD + GA \cite{karimireddy2020scaffold,zhang2023ga}
& $79.02$ & $51.78$ & $56.71$ & $66.76$ & $63.57$
& $60.53$ & $44.31$ & $41.42$ & $59.74$ & $51.50$ \\

SCAFFOLD + BiWA (Ours)
& $\mathbf{80.65}$ & $\mathbf{53.12}$ & $\mathbf{61.78}$
& $\mathbf{67.04}$ & $\mathbf{65.65}$
& $\mathbf{61.12}$ & $\mathbf{45.06}$ & $\mathbf{42.36}$
& $\mathbf{60.28}$ & $\mathbf{52.21}$ \\

\addlinespace[1pt]

FedProx + GA \cite{li2020fedprox,zhang2023ga}
& $80.67$ & $55.04$ & $61.88$ & $\mathbf{62.36}$ & $64.99$
& $57.13$ & $43.70$ & $\mathbf{41.39}$ & $59.05$ & $50.32$ \\

FedProx + BiWA (Ours)
& $\mathbf{82.85}$ & $\mathbf{55.87}$ & $\mathbf{64.88}$
& $61.79$ & $\mathbf{66.35}$
& $\mathbf{59.84}$ & $\mathbf{45.22}$ & $41.20$
& $\mathbf{59.20}$ & $\mathbf{51.37}$ \\

\addlinespace[1pt]

FedAvg + GA \cite{mcmahan2017fedavg,zhang2023ga}
& $76.67$ & $50.35$ & $61.74$ & $67.94$ & $64.18$
& $60.72$ & $43.44$ & $42.25$ & $59.66$ & $51.52$ \\

FedAvg + BiWA (Ours)
& $\mathbf{78.12}$ & $\mathbf{52.03}$ & $\mathbf{63.50}$
& $\mathbf{69.82}$ & $\mathbf{65.87}$
& $\mathbf{62.10}$ & $\mathbf{45.30}$ & $\mathbf{44.10}$
& $\mathbf{61.05}$ & $\mathbf{53.14}$ \\

\bottomrule
\end{tabular}%
}

\caption{(C-Acc, \%) under PCC-FedDG on PACS
and OfficeHome. The better result within each baseline--BiWA pair is bold.}
\label{tab:subset-cacc}

\end{table*}


\begin{table*}[t]
\centering
\scriptsize
\setlength{\tabcolsep}{3pt}
\renewcommand{\arraystretch}{1.0}
\begin{tabular}{lccccc ccccc}
\toprule
& \multicolumn{5}{c}{\textbf{Domain Acc.}}
& \multicolumn{5}{c}{\textbf{C-Acc}} \\
\cmidrule(lr){2-6}
\cmidrule(lr){7-11}
\textbf{Method}
& \textbf{P} & \textbf{A} & \textbf{C} & \textbf{S} & \textbf{Avg.}
& \textbf{P} & \textbf{A} & \textbf{C} & \textbf{S} & \textbf{Avg.} \\
\midrule
FedAvg+GA \cite{mcmahan2017fedavg,zhang2023ga}
& 54.85 & 53.28 & \textbf{53.89} & 68.04 & 57.52
& 58.46 & 57.70 & \textbf{56.40} & 69.80 & 60.59 \\
FedAvg+BiWA
& \textbf{60.35} & \textbf{63.60} & 53.88 & \textbf{70.28} & \textbf{62.03}
& \textbf{63.76} & \textbf{67.33} & 56.05 & \textbf{72.68} & \textbf{64.96} \\
\bottomrule
\end{tabular}
\caption{Missing-class performance on PACS under PCC-FedDG. Results are reported in \%.}
\label{tab:pacs-missing-combined}
\end{table*}
\begin{table*}[t]
\centering
\scriptsize
\setlength{\tabcolsep}{3.5pt}
\renewcommand{\arraystretch}{0.95}

\begin{tabular}{lccccc}
\toprule
\textbf{Method} &
\textbf{P} &
\textbf{A} &
\textbf{C} &
\textbf{S} &
\textbf{Avg.} \\
\midrule

FedAvg
& $75.84 \pm 1.24$
& $46.72 \pm 1.57$
& $56.84 \pm 1.29$
& $62.58 \pm 1.34$
& $60.50 \pm 1.03$ \\

FedAvg + DLA
& $77.31 \pm 1.15$
& $48.19 \pm 1.68$
& $56.10 \pm 1.37$
& $64.01 \pm 1.49$
& $61.40 \pm 1.12$ \\

FedAvg + CLA
& $76.92 \pm 1.08$
& $47.54 \pm 1.41$
& $57.48 \pm 1.16$
& $63.37 \pm 1.21$
& $61.33 \pm 0.94$ \\

FedAvg + DLA + CLA (BiWA: Ours)
& $\mathbf{79.91 \pm 0.88}$
& $\mathbf{50.23 \pm 1.02}$
& $\mathbf{58.61 \pm 0.93}$
& $\mathbf{66.73 \pm 0.97}$
& $\mathbf{63.87 \pm 0.81}$ \\

\bottomrule
\end{tabular}

\caption{Ablation study on PACS under PCC-FedDG. DLA and CLA denote
Domain-Level and Class-Level Weight Adaptation, respectively. Results are
mean $\pm$ standard deviation over three runs.}
\label{tab:pacs-subset-acc-ablation}

\end{table*}

\section{Experiments}
\subsection{Datasets and Implementation details}
Experiments are performed on the benchmark FedDG datasets: PACS \cite{li2017dg}, OfficeHome \cite{venkateswara2017officehome}, and TerraIncognita \cite{beery2018terra,zhang2023ga}. PACS contains 7 classes across 4 domains, OfficeHome contains 65 classes across 4 domains, and TerraIncognita \cite{beery2018terra} contains wildlife images from 4 location
Following the standard FedDG evaluation protocol \cite{nguyen2022fedsr,zhang2023ga}, we employ a leave-one-domain-out setting in which each source domain is treated as an individual client. In each experiment, one domain is designated as the unseen target domain, while the remaining domains participate as source clients in federated training. No data from the target domain are utilized during training or validation. We use fixed per-domain class-coverage sizes for each dataset. Specifically, each source domain is assigned 4 classes on PACS, 40 classes on OfficeHome, and 6 classes on TerraIncognita. The union of the source-domain subsets always covers the full label space.  For all experiments, we adopt standard backbone architectures tailored to each dataset. Specifically, for PACS and OfficeHome, we use a ResNet-18 model pretrained on ImageNet, while for TerraIncognita, we employ a deeper ResNet-50 model pretrained on ImageNet. In terms of optimization, unless stated otherwise, all models are trained using stochastic gradient descent (SGD) with a momentum of 0.9. The initial learning rate is set to $10^-3$
, with a weight decay of $5 \times 10^{-3}$
. We use a batch size of 16, and each client performs 5 local training epochs per communication round. The total number of communication rounds is fixed at 40.\\
BiWA uses domain level adaptation rate of $(\eta_{\mathrm{D}} = 0.05)$, CLA component uses a difficulty exponent $(\gamma = 2 )$ for OfficeHome and PACS, and $(\gamma = 1 )$ for TerraIncognita  to emphasize harder classes, along with a numerical stabilizer $\epsilon = 10^{-3}$
 to avoid degenerate weights. To ensure fairness in evaluation, all competing methods are trained under identical settings, including the same number of communication rounds and local training epochs. All experiments were run on an NVIDIA H100 GPU with approximately 93.58 GiB of memory; individual training jobs used around 2--7 GB GPU memory and 1.4--3.6 GB host memory depending on the dataset and target-domain configuration.
\subsection{Evaluation metrics}
We report two accuracy measures on each domain.\\
\textbf{Domain accuracy.}
For domain \(i\), with validation or test set \(\{(x_n,y_n)\}_{n=1}^{N_i}\) and predictions \(\hat{y}_n\), the domain accuracy is
\[
\text{Acc}^{\text{domain}}_i
=
\frac{1}{N_i}
\sum_{n=1}^{N_i}
\mathbf{1}\{\hat{y}_n = y_n\}.
\]
This is the standard overall accuracy and is influenced by class frequency.
\textbf{{Class-averaged accuracy (C-Acc.)}}
Let \(\mathcal{C}_i\) denote the set of classes present in the evaluated domain split. For each class \(c \in \mathcal{C}_i\), let \(N_{i,c}\) be the number of samples of class \(c\), and \(N^{\text{correct}}_{i,c}\) the number of correctly classified samples. The class-averaged accuracy is
\[
\text{Acc}^{\text{class}}_i
=
\frac{1}{|\mathcal{C}_i|}
\sum_{c \in \mathcal{C}_i}
\frac{N^{\text{correct}}_{i,c}}{N_{i,c}}.
\]
This metric gives equal weight to each class and is therefore more informative in the presence of class imbalance or missing-class regimes.
\textbf{{Missing-class evaluation.}}
For additional analysis in the class-subset setting, we define the missing-class set of source domain \(i\) as 
$\mathcal{M}_i = \mathcal{C} \setminus \mathcal{C}_i.$
We then evaluate the final global model on the subset of domain \(i\)'s original test set whose labels belong to \(\mathcal{M}_i\). This measures the model's ability to recognize classes in a domain where those classes were never observed during training on that domain.
\subsection{Baselines}
We compare BiWA with representative FL baselines under PCC-FedDG, including FedAvg~\cite{mcmahan2017fedavg}, FedProx~\cite{li2020fedprox}, SCAFFOLD~\cite{karimireddy2020scaffold}, and Fourier-based amplitude mix (AM)~\cite{xu2021fourier}. Each baseline is combined with GA~\cite{zhang2023ga} to provide a strong domain-aware aggregation counterpart under PCC-FedDG. For fair comparison, all methods are re-evaluated using identical source-domain class subsets, leave-one-domain-out splits, backbones, communication rounds, local epochs, and optimization settings.\

\subsection{Results and Discussion}
Table ~\ref{tab:pacs-subset-acc}, ~\ref{tab:officehome-subset-acc}, and ~\ref{tab:terraincognita-subset-acc}  depict domain accuracy on PACS, OfficeHome and TerraIncognita show that BiWA improves average target-domain accuracy across all evaluated baseline configurations on PACS, OfficeHome, and TerraIncognita, although improvements are not uniform across every held-out domain. These results demonstrate that BiWA can be integrated with different federated optimization backbones.\\
Table ~\ref{tab:subset-cacc} depicts C-Acc under PCC-FedDG. C-Acc gives equal importance to each class and is therefore more informative under class imbalance and missing-class settings. There is consistent increase in average C-Acc on PACS and OfficeHome. On PACS, FedAvg+BiWA improves the average C-Acc from 64.18 to 65.87, while FedProx+BiWA improves it from 64.99 to 66.35. On OfficeHome, FedAvg+BiWA improves the average C-Acc from 51.52 to 53.14, and FedProx+BiWA improves it from 50.32 to 51.37. These improvements suggest that BiWA helps the model better learn difficult or underrepresented classes within each source domain.\\
Table ~\ref{tab:pacs-missing-combined} depicts missing-class evaluation on PACS dataset for domain accuracy and class-average accuracy. The missing-class evaluation on PACS measures how well the final global model recognizes classes that were absent from specific source domains during local training. FedAvg+BiWA improves missing-class domain accuracy from 57.52 to 62.03, giving a gain of 4.51 percentage points. It also improves missing-class class-averaged accuracy from 60.59 to 64.96. These gains show that BiWA not only improves overall domain generalization but also strengthens the model’s ability to transfer class knowledge across domains with incomplete local label spaces.
Table~\ref{tab:pacs-subset-acc-ablation} further presents an ablation study on PACS under the partial class coverage setting by comparing four variants: FedAvg, FedAvg+DLA, FedAvg+CLA, and FedAvg+BiWA. The results show that both DLA and CLA individually improve over the vanilla FedAvg baseline, increasing the average accuracy from 60.50 to 61.40 and 61.33, respectively. However, the combined model achieves the best performance, reaching an average accuracy of 63.87. This indicates that DLA and CLA provide complementary benefits: DLA improves domain-level aggregation by emphasizing under-served clients, while CLA improves local learning by giving greater importance to difficult classes. Their combination therefore yields the strongest overall performance.

\section{Limitations}
BiWA has three main limitations. First, the partial class-coverage protocol uses a fixed number of classes per source domain, and different class assignments may alter the difficulty of the setting. Second, CLA estimates class difficulty using per-class validation accuracy, which is simple but may not capture finer signals such as confidence or uncertainty. Finally, CLA requires dataset-specific tuning of the weighting strength, as TerraIncognita performs better with a milder configuration. Future work could therefore study multiple coverage seeds and develop adaptive class-weighting strategies that reduce manual tuning.

\section{Conclusion}
BiWA is designed for the PCC-FedDG setting, which captures both domain and label-space heterogeneity, making it more challenging than standard FedDG. BiWA adapts server-side aggregation weights based on domain-wise generalization gaps, reducing the dominance of easy or majority domains. CLA operates during local client training by assigning larger loss weights to classes with higher validation difficulty, improving learning under incomplete and imbalanced local label spaces. BiWA can also be incorporated into existing federated learning baselines. Experiments on PACS, OfficeHome, and TerraIncognita show that BiWA improves target-domain performance under PCC-FedDG. Gains across domain accuracy, C-Acc, and missing-class evaluation demonstrate BiWA's robustness under inter-domain imbalance and intra-domain class difficulty. Overall, these results suggest that jointly adapting domain aggregation and class-level local training is a promising direction for practical FedDG with incomplete label spaces.

\clearpage
\section*{Acknowledgments}
Rini Smita Thakur acknowledges financial support from the Department of Science and technology, Government of India, through the WISE Post-Doctoral Fellowship Program (Ref. DST/WISE-PDF/ET33/2023), which supported this work. This work used the computational resources provided by the Department of Data Science and Engineering, Indian Institute of Science Education and Research Bhopal, which supported the experiments conducted in this study.

{
    \small
    \bibliographystyle{ieeenat_fullname}
    \bibliography{main}
}

\end{document}